\documentclass[letterpaper]{article} 
\usepackage[preprint]{aaai2027}  
\usepackage[hyphens]{url}  
\usepackage{graphicx} 
\usepackage{natbib}  
\usepackage{caption} 
\usepackage{algorithm}
\usepackage{algorithmic}
\usepackage[utf8]{inputenc} 
\usepackage[T1]{fontenc}    
\usepackage{url}            
\usepackage{booktabs}       
\usepackage{amsfonts}       
\usepackage{nicefrac}       
\usepackage{microtype}      
\usepackage{xcolor}         
\usepackage{colortbl}
\definecolor{opqcolor}{HTML}{DAE3F5}

\usepackage{graphicx}

\usepackage{amsmath}
\usepackage{amssymb}
\usepackage{mathtools}
\usepackage{amsthm}

\usepackage{algorithm}
\usepackage{algorithmic}

\usepackage{multirow}
\usepackage{newfloat}
\usepackage{listings}
\DeclareCaptionStyle{ruled}{labelfont=normalfont,labelsep=colon,strut=off} 
\floatstyle{ruled}
\newfloat{listing}{tb}{lst}{}
\floatname{listing}{Listing}

\usepackage{booktabs}

\title{Outlier-Preserved Quantization for Speculative Decoding}
\author{
    Ziyang Ma\textsuperscript{\rm 1}\equalcontrib,
    Zihong Zhang\textsuperscript{\rm 2}\equalcontrib,
    Zuchao Li\textsuperscript{\rm 2}\corresponding,
    Baoyuan Qi\textsuperscript{\rm 3}
}
\affiliations{
    \textsuperscript{\rm 1}School of Computer Science, Wuhan University, Wuhan, China\\
    \textsuperscript{\rm 2}School of Artificial Intelligence, Wuhan University, Wuhan, China\\
    \textsuperscript{\rm 3}Xiaomi, Beijing, China\\
    \{maziyang, zhangzihong, zcli-charlie\}@whu.edu.cn\\
    qibaoyuan@xiaomi.com
}

\begin{document}

\makeatletter
\let\OPQOriginalFootnoteSymbol\@fnsymbol
\def\@fnsymbol#1{%
  \ifcase#1\or
    \TextOrMath{\textdagger}{\dagger}%
  \or
    \TextOrMath{\textasteriskcentered}{*}%
  \else
    \OPQOriginalFootnoteSymbol{#1}%
  \fi}
\makeatother
\maketitle
\makeatletter
\let\@fnsymbol\OPQOriginalFootnoteSymbol
\makeatother

\begin{abstract}
Quantizing a draft model reduces its execution cost but can lower speculative acceptance, offsetting the benefit of faster drafting. We propose OPQSpec, an acceptance-oriented quantization framework for speculative decoding. OPQSpec combines activation-weighted reconstruction, cosine similarity, and a feature-distribution KL proxy to score mixed-precision candidates against the full-precision draft. The resulting allocation protects sensitive weight sublayers while compressing the draft. An empirical pre-verification window overlaps low-bit drafting with target verification and reduces work discarded after rejection. Experiments across Llama-2, CodeLlama, and Vicuna achieve end-to-end speedups of up to $6.06\times$ over autoregressive target decoding. With the PEARL pipeline fixed, OPQSpec improves mean accepted tokens from 5.76 to 6.48 for the 7B$\rightarrow$70B pair. These results demonstrate the value of evaluating draft quantization through both acceptance and execution cost.
Code: \url{https://github.com/whucs21Mzy/OPQSpec}.
\end{abstract}


\section{Introduction}

Inference latency and memory bandwidth constrain the deployment of Large Language Models (LLMs)~\cite{llama2, codellama, deepseek}. Speculative decoding (SD)~\cite{SD, SpeculativeSampling} reduces target-model calls by proposing tokens with a smaller draft and verifying them in parallel. Parallel execution can further overlap drafting and verification~\cite{pearl}. The resulting speedup depends on both draft cost and acceptance: a faster draft helps only if enough of its proposals survive verification.

\begin{figure}[htbp]
    \centering
    \includegraphics[width=0.9\linewidth]{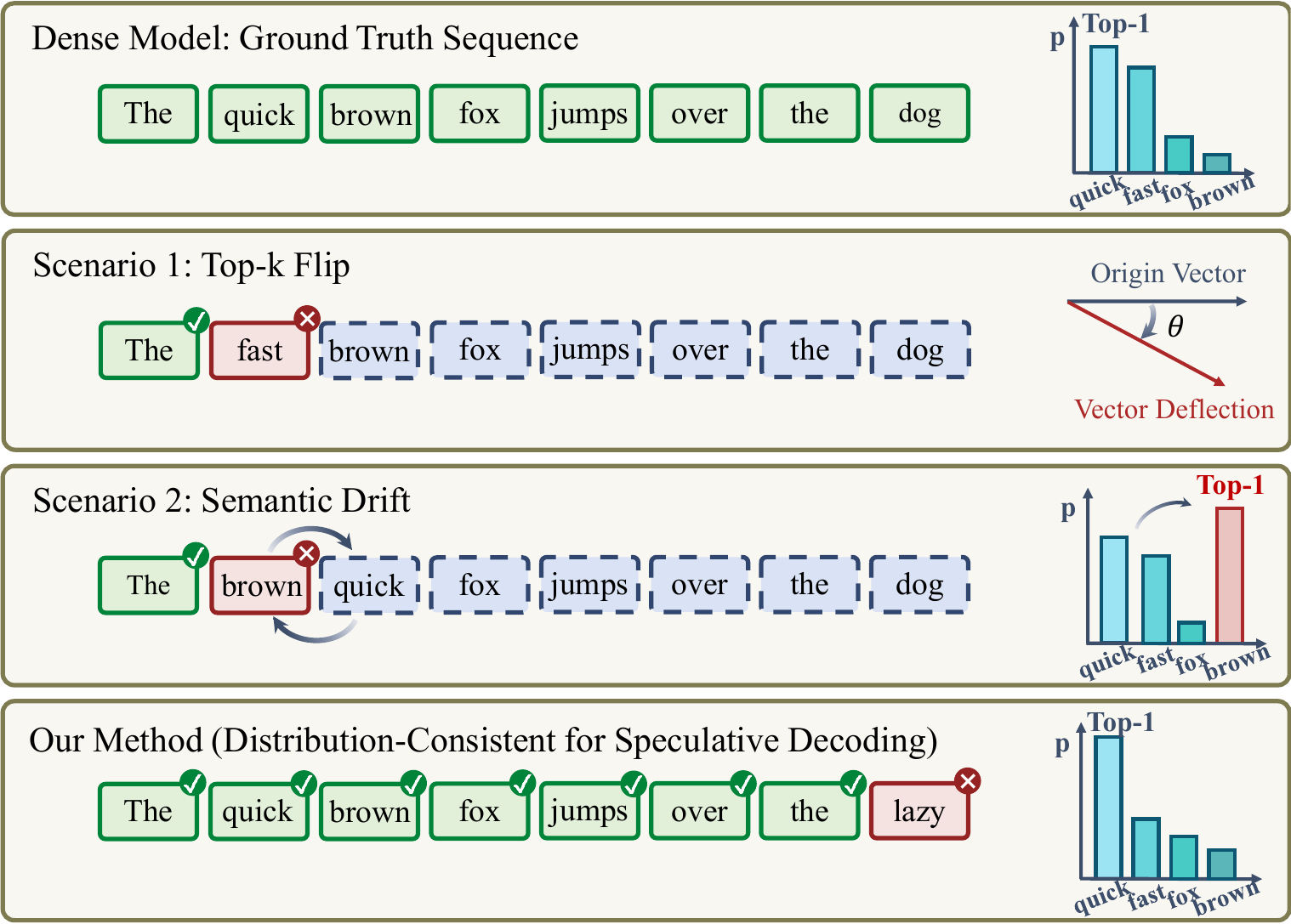}
    \caption{The Speculative Gap: quantization can alter token rankings even when the generated text remains semantically plausible.}
    \label{fig:Improvement_concept}
\end{figure}

\begin{figure*}[t]
    \centering
    \includegraphics[width=\textwidth]{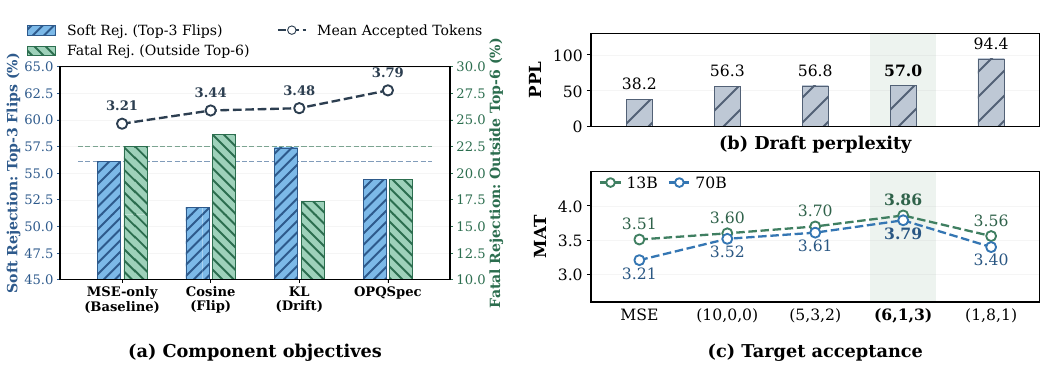}
    \caption{The Speculative Gap for 3-bit Llama-2-7B drafts: (a) component diagnostics with a 70B target; (b) Penn Treebank PPL; (c) MT-Bench MAT ($\gamma=10$). Tuples give outlier/KL/cosine ratios.}
    \label{fig:Improvement_empirical}
\end{figure*}

Low-bit quantization reduces draft memory traffic, but its effect on acceptance requires separate consideration. Methods such as GPTQ~\cite{gptq} and AWQ~\cite{awq} prioritize reconstruction fidelity or standalone model quality. In speculative decoding, a small change in output probabilities can instead alter verification decisions, even when generated text remains semantically plausible. We call this mismatch the \textit{Speculative Gap}: low perplexity (PPL) or mean squared error (MSE) need not imply high acceptance against the target (Figure~\ref{fig:Improvement_empirical}; Appendix~\ref{app:ppl}).

We study this gap using two prediction diagnostics: \textbf{Soft Rejections}, which track local top-$k$ ranking flips, and \textbf{Fatal Rejections}, which track proposals outside a high-probability target set (Figure~\ref{fig:Improvement_concept}). Experiments with a 70B target (Figure~\ref{fig:Improvement_empirical}) show that cosine and feature KL criteria reduce different diagnostic errors; combining them with activation-weighted reconstruction improves Mean Accepted Tokens (MAT). This motivates preserving salient activation responses, feature directions, and relative channel profiles together. A second issue arises during execution: when a proposal is rejected early, computation on its dependent suffix is discarded. Faster drafting therefore needs a verification schedule that also limits this wasted work.

OPQSpec addresses these two issues through acceptance-oriented quantization and empirical pre-verification. We score quantization candidates against the full-precision draft using activation-weighted reconstruction, cosine similarity, and feature KL. The scores guide precision allocation across attention and MLP sublayers under a weight budget. During inference, the target verifies a short prefix while the draft generates the remaining proposals; dependent work is cancelled on rejection. Controlled comparisons evaluate quantization under a common decoding pipeline and scheduling with fixed draft weights, connecting both choices to end-to-end performance.

\section{Related Work}
\subsection{Model Compression and Inference Acceleration}
Model compression accelerates inference by alleviating compute and memory bottlenecks. Pruning methods achieve this by removing redundant structures, such as attention channels \cite{Slicegpt, FLAP, loraprune} or entire transformer layers \cite{SLEB, ShortenedLlama, shortgpt}, or by enforcing unstructured sparsity \cite{sparsegpt, wanda}, though the latter often requires specialized kernels. Alternatively, low-rank decomposition strategies \cite{losa, flatllm, sola} reduce parameter dimensionality to speed up dense operator execution.

Quantization reduces weight storage and memory traffic. LLM.int8() \cite{LLM.int8} handles activation outliers in higher precision, while SmoothQuant \cite{smoothquant} uses scaling to support W8A8 execution. At lower precision, GPTQ \cite{gptq} uses Hessian-guided weight updates, and ExLlamaV2 \cite{exllamav2} supports mixed-precision compression. Outlier-aware methods \cite{outlier} and activation-guided scaling in AWQ \cite{awq} emphasize sensitivity when preserving model quality. Efficient kernels such as Marlin \cite{SparseMarlin} are needed to turn reduced storage into faster inference. XQuant~\cite{xquant} uses data-free calibration and cross-layer compression for ultra-low-bit KV caches.

\subsection{Speculative Decoding}
Speculative decoding follows a draft-then-verify procedure \cite{SD, SpeculativeSampling}, with proposals obtained through retrieval, target computations, or draft models. Retrieval methods use context $n$-gram matching \cite{Lookahead, pld, rest}, while other methods reuse the target's logits \cite{token-recycle, logitspec, racer}. Learned drafts include Medusa's decoding heads \cite{medusa}, EAGLE-3's additional Transformer layer \cite{eagle3}, SpecFormer's parallel forecasting architecture \cite{specformer}, and DFlash2's block proposals \cite{dflash2model}. Self-speculative decoding reuses target layers \cite{self-spec}, and Ouroboros uses phrase pools to extend draft proposals \cite{Ouroboros}.

Execution and compression provide further opportunities for acceleration. PEARL \cite{pearl} separates pre-verification and post-verification to overlap drafting with target computation. ECHO~\cite{echo} combines early-layer draft-tree exploration with full-model verification, using early- and final-layer bonus logits to update proposals. SpecMQuant \cite{SpecMQuant} combines quantized drafts with Marlin operators and the EAGLE-2 architecture. OPQSpec studies acceptance-oriented precision allocation and the verification schedule for low-bit drafts.

\begin{figure*}[t]
    \centering
    \includegraphics[width=1\textwidth]{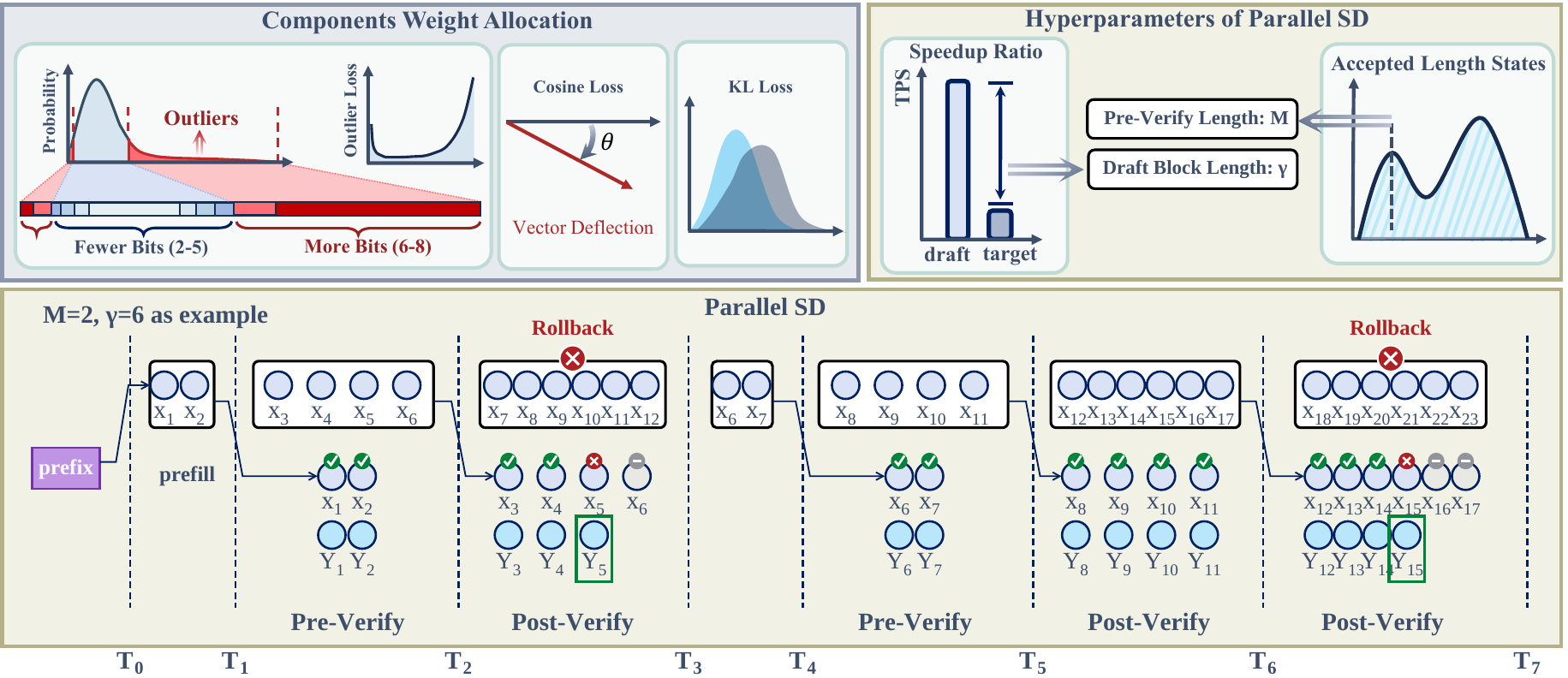}
    \caption{OPQSpec combines acceptance-oriented mixed-precision quantization with parallel verification. With $M=W_{\mathrm{emp}}=2$ and $\gamma=6$, the example starts with a two-token prefix and four-token suffix; later blocks contain six tokens. Gray marks denote discarded proposals; $T_i$ index pipeline stages.}
    \label{fig:main_figure}
\end{figure*}

\section{Preliminaries}
\label{sec:preliminaries}

\subsection{Standard Speculative Decoding}
Speculative decoding \cite{SD, SpeculativeSampling} accelerates a target model $P$ using proposals from a draft $Q$. Given a prefix $x_{<t}$, $Q$ autoregressively generates $K$ candidate tokens. A target forward pass computes distributions $\{p_i\}_{i=t}^{t+K-1}$ at the corresponding causal prefixes. Each candidate $\tilde{x}_i$ is accepted with probability
\begin{equation}
    P(\text{accept } \tilde{x}_i) = \min\left(1, \frac{p_i(\tilde{x}_i)}{q_i(\tilde{x}_i)}\right)
    \label{eq:acceptance}
\end{equation}
If a candidate $\tilde{x}_j$ is rejected, the remaining candidates are discarded, and a corrective token is resampled from a rectified distribution $p'_{j}(x) \propto \max(0, p_j(x) - q_j(x))$. At each verified prefix, this acceptance/correction kernel preserves the target distribution.

\subsection{Hessian-guided Weight Quantization}
Post-Training Quantization (PTQ) maps high-precision weights $W \in \mathbb{R}^{d_{out} \times d_{in}}$ to low-bit representations $\hat W$ using calibration inputs $X$. GPTQ \cite{gptq} minimizes the layer-wise reconstruction error $\|WX-\hat W X\|_F^2$.

This quadratic objective has Hessian $H=2XX^\top$. Let $F$ index the current unquantized weights in a row and $H_F=H[F,F]$. Quantizing $w_q$, with $q\in F$, gives the compensating update
\begin{equation}
    \delta_F = - \frac{w_q - \text{quant}(w_q)}{[H_F^{-1}]_{qq}} \cdot (H_F^{-1})_{:, q}
    \label{eq:hessian_update}
\end{equation}
where $[H_F^{-1}]_{qq}$ is the corresponding diagonal element of the restricted inverse Hessian. We use this update when reconstructing candidate weights.

\subsection{Memory Traffic in Low-Bit Decoding}
Autoregressive decoding at small batch sizes is often limited by weight memory traffic. Backends such as ExLlamaV2 \cite{exllamav2} load packed weights and dequantize them within the inference kernel. If weight transfer dominates, the ideal speedup relative to 16-bit weights is
\begin{equation}
\eta = \frac{16 \cdot \sum_{i=1}^{L} N_i}{\sum_{i=1}^{L} N_i b_i}
\end{equation}
where $N_i$ counts weights stored at $b_i$ bits. This ratio describes the reduction in weight traffic; realized draft throughput also depends on kernel execution and dequantization cost. Speculative speedup additionally depends on how many proposals the target accepts.

\section{Methodology}
\label{sec:method}

\subsection{Quantization Objectives}
We score quantization candidates against full-precision (FP) draft activations on WikiText-2. In Eqs.~\eqref{eq:saliency}--\eqref{eq:feature_kl}, $Y,h$ denote the reference activations and $\hat{Y},\hat{h}$ their quantized counterparts. The score combines sensitivity to salient responses, feature direction, and relative channel profiles. Appendix~\ref{app:score_normalization} details the calibration and scoring pipeline, summarized in Algorithm~\ref{alg:opqspec_quant}.

\paragraph{Outlier-Aware Reconstruction.} Uniform MSE assigns equal weight to errors at all output coordinates. We instead give larger penalties to errors at high-magnitude activations. For the FP and quantized sublayer outputs $Y$ and $\hat Y$, we define the saliency matrix
\begin{equation}
    \mathbf{S} = \frac{(|Y| + \epsilon)^\alpha}{\text{mean}((|Y| + \epsilon)^\alpha)}
    \label{eq:saliency}
\end{equation}
where $\alpha\in[1.0,2.0]$ controls the emphasis on large responses; we use $\alpha=1.5$. The weighted reconstruction loss is
\begin{equation}
    \mathcal{L}_{W\text{-}MSE} = \text{mean}\left( \mathbf{S} \odot (Y - \hat{Y})^2 \right)
    \label{eq:weighted_mse}
\end{equation}
For a linear projection, $Y=WX$ and $\hat Y=\hat W X$. The loss evaluates the effect of weight quantization on salient output responses and guides precision assignment for the candidate sublayer.

\paragraph{Directional and Distributional Preservation.} The cosine loss $\mathcal{L}_{cos}=1-\cos(Y,\hat{Y})$ penalizes changes in feature direction. To compare relative channel profiles, we apply softmax across channels at temperature $\tau$. For an activation vector $h$, the reference and quantized profiles are $P_{ref}=\mathrm{Softmax}(h/\tau)$ and $P_{test}=\mathrm{Softmax}(\hat h/\tau)$. Their KL penalty is
\begin{equation}
    \mathcal{L}_{\mathrm{KL}} = D_{\mathrm{KL}}(P_{ref} \| P_{test}) = \sum P_{ref} \log\frac{P_{ref}}{P_{test}}
    \label{eq:feature_kl}
\end{equation}
This feature KL is a proxy for preserving draft behavior. We normalize the criteria as
\[
\begin{aligned}
\mathcal A_{\mathrm{outlier}}&=\exp\!\left[-\frac{\mathcal L_{W\text{-}MSE}}{\operatorname{mean}(Y^2)+\epsilon}\right],\\
\mathcal A_{\mathrm{KL}}&=\exp[-\mathcal L_{\mathrm{KL}}],\qquad
\mathcal A_{\cos}=(1+\cos(Y,\hat Y))/2,
\end{aligned}
\]
and combine them as
\begin{equation}
    \mathcal{S}_{total} = \lambda_1 \mathcal{A}_{outlier} + \lambda_2 \mathcal{A}_{\mathrm{KL}} + \lambda_3 \mathcal{A}_{\cos}
    \label{eq:hybrid_score}
\end{equation}
Each score $\mathcal{A}$ lies in $[0,1]$, with $\lambda_i\geq0$ and $\sum_i\lambda_i=1$, so $\mathcal{S}_{total}\in[0,1]$. We use outlier/KL/cosine weights 0.6/0.1/0.3 and feature temperature $\tau=10$.

At a fixed prefix, let $p,q,\hat q$ denote the target, FP-draft, and quantized-draft output distributions. Standard speculative sampling has expected one-token acceptance $a(p,q)=1-\operatorname{TV}(p,q)$. The reverse triangle inequality gives
\[
 |a(p,\hat q)-a(p,q)|\leq\operatorname{TV}(q,\hat q).
\]
Preserving the FP draft's output distribution therefore limits the acceptance change introduced by quantization. Appendix~\ref{app:theory} derives this bound and analyzes the feature criteria; Appendix~\ref{app:output_diagnostics} reports output KL, TV, and greedy MAT for scale-calibrated drafts.

\begin{table*}[t]
\centering
\small
\renewcommand{\arraystretch}{0.9}
\setlength{\tabcolsep}{7pt}
\begin{tabular}{ll ccccccc}
\toprule
\multirow{2}{*}{\textbf{Task}} & \multirow{2}{*}{\textbf{Method}} & \multicolumn{2}{c}{\textbf{Llama-2-Chat}} & \multicolumn{3}{c}{\textbf{CodeLlama-Inst.}} & \multicolumn{2}{c}{\textbf{Vicuna}} \\
\cmidrule(lr){3-4} \cmidrule(lr){5-7} \cmidrule(lr){8-9}
 & & \textbf{7B$\rightarrow$13B} & \textbf{7B$\rightarrow$70B} & \textbf{7B$\rightarrow$13B} & \textbf{7B$\rightarrow$34B} & \textbf{7B$\rightarrow$70B} & \textbf{7B$\rightarrow$13B} & \textbf{7B$\rightarrow$33B} \\
\midrule
\multirow{4}{*}{\textbf{HumanEval}} 
 & Lookahead & 1.75$\times$ & 2.55$\times$ & 2.19$\times$ & 2.87$\times$ & 2.92$\times$ & 1.27$\times$ & 1.68$\times$ \\
 & Ouroboros & 1.66$\times$ & 3.41$\times$ & 2.70$\times$ & 3.13$\times$ & 3.19$\times$ & 1.24$\times$ & 1.54$\times$ \\
 & PEARL     & 1.56$\times$ & 3.46$\times$ & 2.18$\times$ & 3.04$\times$ & 3.15$\times$ & 1.54$\times$ & 2.03$\times$ \\
\rowcolor{opqcolor} \cellcolor{white} & \textbf{OPQSpec} & \textbf{3.02$\times$} & \textbf{3.66$\times$} & \textbf{4.01$\times$} & \textbf{6.06$\times$} & \textbf{3.78$\times$} & \textbf{2.92$\times$} & \textbf{3.10$\times$} \\
\midrule
\multirow{4}{*}{\textbf{GSM8K}} 
 & Lookahead & 1.14$\times$ & 2.23$\times$ & 2.14$\times$ & 2.39$\times$ & 1.94$\times$ & 1.08$\times$ & 1.59$\times$ \\
 & Ouroboros & 1.29$\times$ & 2.61$\times$ & 1.90$\times$ & 2.96$\times$ & 3.78$\times$ & 1.05$\times$ & 2.05$\times$ \\
 & PEARL     & 1.55$\times$ & 3.01$\times$ & 1.72$\times$ & 2.95$\times$ & 3.66$\times$ & 1.45$\times$ & 2.14$\times$ \\
\rowcolor{opqcolor} \cellcolor{white} & \textbf{OPQSpec} & \textbf{2.59$\times$} & \textbf{3.51$\times$} & \textbf{3.82$\times$} & \textbf{5.13$\times$} & \textbf{5.32$\times$} & \textbf{3.08$\times$} & \textbf{3.28$\times$} \\
\midrule
\multirow{4}{*}{\textbf{MT-Bench}} 
 & Lookahead & 1.30$\times$ & 2.01$\times$ & 2.29$\times$ & 2.18$\times$ & 2.31$\times$ & 0.78$\times$ & 1.40$\times$ \\
 & Ouroboros & 0.86$\times$ & 3.24$\times$ & 1.68$\times$ & 1.56$\times$ & 2.50$\times$ & 0.80$\times$ & 1.07$\times$ \\
 & PEARL     & 1.54$\times$ & 3.03$\times$ & 1.56$\times$ & 2.99$\times$ & 3.26$\times$ & 1.55$\times$ & 2.83$\times$ \\
\rowcolor{opqcolor} \cellcolor{white} & \textbf{OPQSpec} & \textbf{2.56$\times$} & \textbf{3.78$\times$} & \textbf{2.99$\times$} & \textbf{4.18$\times$} & \textbf{4.76$\times$} & \textbf{2.70$\times$} & \textbf{3.64$\times$} \\
\bottomrule
\end{tabular}
\caption{End-to-end speedup over autoregressive (AR) target decoding on HumanEval, GSM8K, and MT-Bench, with 512 output tokens. All drafts have 7B parameters. \textbf{Bold} marks the highest speedup for each model pair and task.}
\label{tab:main_results}
\end{table*}

\subsection{Mixed-Precision Allocation and Reconstruction}

We select an encoding candidate $b_k$ for each attention or MLP sublayer $k$ from $\mathcal{B}=\{b^{(1)},b^{(2)},\dots,b^{(n)}\}$. Each candidate specifies a bit mixture, group sizes, and scale representation. The allocation minimizes aggregate score degradation under a storage budget:
\begin{equation}
\begin{aligned}
    \min_{\{b_k\}}\quad &\sum_{k=1}^{N_{\mathrm{sub}}} \left( 1 - \mathcal{S}_{total, k}(b_k) \right)^p\\
    \text{s.t.}\quad &\sum_{k=1}^{N_{\mathrm{sub}}} \operatorname{cost}_k(b_k) \leq W_{budget}.
\end{aligned}
\end{equation}
Here $N_{\mathrm{sub}}$ counts sublayers, and $\operatorname{cost}_k(b_k)$ includes packed weight codes, scales, and metadata in bits. For $N_k$ weights, the stored bpw is $\operatorname{cost}_k(b_k)/N_k$. The exponent $p\in[1.5,3.5]$ gives relatively more weight to larger score degradation. We search assignments by simulated annealing, then reconstruct the selected weights with Eq.~\eqref{eq:hessian_update} using each candidate's bit mixture and groups. The hybrid score determines which sublayers receive additional storage; reconstruction compensates for rounding error within each assignment. Appendix~\ref{app:allocation_profile} compares the allocation profiles with MSE (Figure~\ref{fig:bitwidth_allocation}) and evaluates depth-uniform, greedy, and joint allocation with calibration-selected score normalization under a 3.0 stored-body-bpw cap (Table~\ref{tab:allocation_controls}).

\subsection{Parallel Decoding with Pre-Verification}
\label{sec:parallel}
OPQSpec builds on parallel drafting and verification \cite{pearl}. When the quantized draft is faster than the target ($t_q\ll t_p$), overlapping these stages can reduce idle time.

Verifying a full window of $\gamma$ proposals also computes suffix positions that are discarded after an early rejection. The observed acceptance profiles contain both long accepted runs and abrupt failures. Let $A_i$ denote acceptance of proposal $i$. We describe this pattern heuristically as
\begin{equation}
    P(A_i | A_{<i}) \approx
        \begin{cases}
            1 - \epsilon, & \text{if } \tilde{x}_i \in \text{Stable Region} \\
            \delta, & \text{if } \tilde{x}_i \in \text{Critical Token}
        \end{cases}
\end{equation}
where $\delta\ll1-\epsilon$ represents a local drop in acceptance. Appendix~\ref{app:entropy} examines this pattern using target entropy, output disagreement, and recorded rejection events.

We select $M=W_{\mathrm{emp}}$ from WikiText-2 accepted lengths before benchmark evaluation. Algorithm~\ref{alg:preverify_main} overlaps verification of the initial $M$ proposals with drafting of their $\gamma-M$ suffix, then continues with $\gamma$-token blocks. For an ideal pipeline of $m$ independent segments with constant stage durations $d,v$ and no cancellation, the completion time is
\begin{equation}
    T_{\mathrm{ideal}}=d+v+(m-1)\max\{d,v\}.
\end{equation}
Measured wall time includes communication, cancellation, and cache updates. Appendix~\ref{app:latency} gives the stage recurrence and the critical paths of the pre-verification and continuation stages.

Here $c$ is committed output and $b$ is unverified. $\mathrm{Draft}(u,n)$ records $\mathcal Q_i=\hat q(\cdot\mid u\Vert b_{<i})$. $\mathrm{Verify}$ evaluates the target at those same causal prefixes and tests each proposal once in order. In sampling mode it uses the stored $\mathcal Q_i$ in Eq.~\eqref{eq:acceptance}, returning $(b,\mathrm{true})$ on full acceptance or the accepted prefix plus a residual correction with $o=\mathrm{false}$ at the first rejection. $\mathrm{Commit}$ enforces EOS and length limits. $\mathrm{Await}(F)$ returns the pending draft result. $\mathrm{Cancel}(F)$ waits for its writes before $\mathrm{ResetCaches}$ trims both caches before the correction token and processes that token.

\begin{algorithm}[t]
\caption{Parallel Verification with Committed Prefixes}
\label{alg:preverify_main}
\textbf{Input:} prompt $c$, draft $\hat q$, target $p$\\
\textbf{Parameters:} $\gamma>1$, $1\leq M=W_{\mathrm{emp}}<\gamma$\\
\textbf{Output:} committed sequence $c$
\begin{algorithmic}[1]
\STATE $(b,\mathcal Q)\gets\mathrm{Draft}(c,M)$; $n\gets\gamma-M$
\WHILE{the output stopping rule is not met}
  \STATE $F\gets\mathrm{LaunchDraft}(c\Vert b,n)$
  \STATE $(s,o)\gets\mathrm{Verify}(c,b,\mathcal Q)$
  \STATE $c\gets\mathrm{Commit}(c,s)$
  \IF{the output stopping rule is met}
    \STATE $\mathrm{Cancel}(F)$; \textbf{return} $c$
  \ENDIF
  \IF{$o=\mathrm{true}$}
    \STATE $(b,\mathcal Q)\gets\mathrm{Await}(F)$; $n\gets\gamma$
  \ELSE
    \STATE $\mathrm{Cancel}(F)$; $\mathrm{ResetCaches}(c)$
    \STATE $(b,\mathcal Q)\gets\mathrm{Draft}(c,M)$; $n\gets\gamma-M$
  \ENDIF
\ENDWHILE
\STATE \textbf{return} $c$
\end{algorithmic}
\end{algorithm}

With independent proposal and verification randomness, token $v$ has emission mass
\[
 \min\{p(v),\hat q(v)\}+\max\{p(v)-\hat q(v),0\}=p(v).
\]
Applying this kernel at each committed prefix preserves the target output law. Greedy verification instead accepts matching target argmax tokens and emits the target argmax at the first mismatch. Algorithm~\ref{alg:opqspec_parallel} in Appendix~\ref{app:verification} specifies the verification kernel, including probability bookkeeping and correction sampling.

\section{Experiments}
\subsection{Experimental Setup}
\label{app:setup}
\paragraph{Baselines and Metrics.} We evaluate both the full decoding system and the contribution of draft quantization. The main comparison (Table~\ref{tab:main_results}) includes Lookahead \cite{Lookahead}, Ouroboros \cite{Ouroboros}, and PEARL \cite{pearl}, which use $n$-gram retrieval, phrase pools, and parallel verification, respectively. We also include QSpec \cite{qspec} with W4A16 target weights and QuantSpec \cite{quantspec} with INT8 target KV caches.

Controlled serial experiments hold the draft window $\gamma$ fixed and compare SmoothQuant~\cite{smoothquant}, AWQ~\cite{awq}, GPTQ~\cite{gptq}, EXL2~\cite{exllamav2}, and OPQSpec. We report end-to-end speedup relative to autoregressive target decoding and Mean Accepted Tokens (MAT) \cite{spec-bench}, the number of accepted draft proposals per logical verification cycle. MAT excludes corrective or bonus target tokens and is bounded by the proposal window. Fixed-PEARL controls separate quantization and scheduling.

\begin{table}[!tb]
\centering
\small
\setlength{\tabcolsep}{1.5pt}
\begin{tabular}{llccc}
\toprule
\textbf{Method (Format)} & \textbf{Engine} & \textbf{Draft Spd.} & \textbf{MAT$\uparrow$} & \textbf{E2E Spd.$\uparrow$} \\
\midrule
SmoothQ.-W8A8 (Sym) & vLLM & 2.37$\times$ & \textbf{3.25} & 1.55$\times$ \\
AWQ-4bit (Asym) & vLLM & 3.41$\times$ & 3.03 & 1.76$\times$ \\
AWQ-4bit (Sym) & vLLM & 4.32$\times$ & 2.99 & 1.96$\times$ \\
GPTQ-4bit (Sym) & vLLM & 2.80$\times$ & 3.01 & 1.65$\times$ \\
EXL2-4bit (Sym, MSE) & EXL2 & \textbf{4.96}$\times$ & 3.01 & 2.67$\times$ \\
\rowcolor{opqcolor} \textbf{OPQSpec-4bit (Ours)} & EXL2 & \textbf{4.96$\times$} & \underline{3.16} & \textbf{2.87$\times$} \\
\midrule
EXL2-3bit (Sym, MSE) & EXL2 & \textbf{5.47$\times$} & 2.77 & 2.70$\times$ \\
\rowcolor{opqcolor} \textbf{OPQSpec-3bit (Ours)} & EXL2 & \textbf{5.47$\times$} & \textbf{2.83} & \textbf{2.89$\times$} \\
\bottomrule
\end{tabular}
\caption{Draft quantization under serial speculative decoding with Llama-2-7B$\rightarrow$13B and $\gamma=6$. Draft speedup and end-to-end speedup use FP16 drafting and AR target decoding as their respective baselines.}
\label{tab:speed}
\end{table}

\begin{table*}[t]
\centering
\small
\setlength{\tabcolsep}{8pt} 
\renewcommand{\arraystretch}{0.88} 
\begin{tabular}{llccc}
\toprule
\textbf{Framework} & \textbf{Target Precision} & \textbf{MT-Bench Spd.} & \textbf{GSM8K Spd.} & \textbf{HumanEval Spd.} \\
\midrule
QSpec & \textbf{Lossy} (W4A16) & 2.96$\times$* & 2.73$\times$ & 2.76$\times$ \\
QuantSpec & \textbf{Lossy} (INT8 KV) & 0.71$\times$ & 0.71$\times$ & 0.71$\times$ \\
\rowcolor{opqcolor} \textbf{OPQSpec} & \textbf{FP16} (W16A16) & \textbf{2.54$\times$} & \textbf{3.29$\times$} & \textbf{3.00$\times$} \\
\bottomrule
\end{tabular}
\caption{Speculative decoding with different target-precision settings for Llama-3-8B. QSpec quantizes target weights to W4A16, QuantSpec uses INT8 target KV caches, and OPQSpec retains the FP16 target. \textit{*QSpec evaluates only the first turn of MT-Bench.}}
\label{tab:lossy_comparison}
\end{table*}

\begin{table}[!t]
\centering
\footnotesize
\setlength{\tabcolsep}{2.5pt}
\begin{tabular}{lcccc}
\toprule
\textbf{Model Pair} & \textbf{Ouro.} & \textbf{Q-only} & \textbf{P-only} & \textbf{Full} \\
\midrule
CL 7B$\rightarrow$13B-Inst. & 2.70$\times$ & \underline{2.73$\times$} & 2.18$\times$ & \textbf{4.01$\times$} \\
CL 7B$\rightarrow$34B-Inst. & 3.13$\times$ & \underline{4.09$\times$} & 3.04$\times$ & \textbf{6.06$\times$} \\
Vicuna 7B$\rightarrow$13B & 1.24$\times$ & \underline{1.80$\times$} & 1.54$\times$ & \textbf{2.92$\times$} \\
Vicuna 7B$\rightarrow$33B & 1.54$\times$ & \underline{2.25$\times$} & 2.03$\times$ & \textbf{3.10$\times$} \\
Llama-2 7B$\rightarrow$13B & 1.66$\times$ & \underline{2.18$\times$} & 1.56$\times$ & \textbf{3.02$\times$} \\
\bottomrule
\end{tabular}
\caption{Contributions of quantization (Q) and parallel execution (P). Q-only uses a 3bpw draft with serial verification; P-only uses an unquantized draft with parallel verification; Full combines both.}
\label{tab:ablation_synergy}
\end{table}

\begin{table}[!t]
\centering
\small
\setlength{\tabcolsep}{4pt}
\begin{tabular}{clrrrr}
\toprule
\textbf{Target} & \textbf{Score} & \textbf{MAT}$\uparrow$ & \textbf{Full}$\uparrow$ & \textbf{Soft}$\downarrow$ & \textbf{Fatal}$\downarrow$ \\
\midrule
\multirow{8}{*}{\textbf{13B}} & MSE-only & 3.51 & 12.88 & 60.62 & 14.37 \\
 & $\mathcal{O}(10,0,0)$ & 3.60 & 13.88 & 61.00 & 15.00 \\
 & $\mathcal{O}(0,10,0)$ & 3.61 & 14.21 & 59.38 & \textbf{12.88} \\
 & $\mathcal{O}(0,0,10)$ & 3.55 & 12.95 & 56.50 & 18.00 \\
 & $\mathcal{O}(0,5,5)$ & 3.50 & 12.75 & 60.12 & 14.37 \\
 & $\mathcal{O}(5,5,0)$ & 3.63 & 15.00 & 58.32 & 13.63 \\
 & $\mathcal{O}(5,0,5)$ & 3.61 & 13.50 & \textbf{56.12} & 15.88 \\
 & \textbf{$\mathcal{O}(6,1,3)$} & \textbf{3.86} & \textbf{17.25} & 57.12 & 13.75 \\
\midrule
\multirow{8}{*}{\textbf{70B}} & MSE-only & 3.21 & 12.63 & 56.12 & 22.50 \\
 & $\mathcal{O}(10,0,0)$ & 3.52 & 13.63 & 55.88 & 17.95 \\
 & $\mathcal{O}(0,10,0)$ & 3.48 & 13.31 & 57.38 & \textbf{17.38} \\
 & $\mathcal{O}(0,0,10)$ & 3.44 & 12.89 & \textbf{51.75} & 23.62 \\
 & $\mathcal{O}(0,5,5)$ & 3.45 & 13.00 & 55.75 & 22.38 \\
 & $\mathcal{O}(5,5,0)$ & 3.47 & 13.75 & 57.63 & 19.25 \\
 & $\mathcal{O}(5,0,5)$ & 3.49 & 13.81 & 53.62 & 22.11 \\
 & \textbf{$\mathcal{O}(6,1,3)$} & \textbf{3.79} & \textbf{16.88} & 54.38 & 19.38 \\
\bottomrule
\end{tabular}
\caption{Component ablation with 3-bit Llama-2-7B drafts and FP16 targets on MT-Bench ($\gamma=10$). $\mathcal{O}$ lists outlier/KL/cosine weight ratios, normalized to sum one. Full denotes acceptance of all $\gamma$ proposals. Soft measures top-three ranking flips; Fatal measures proposals outside the target's top-six set. Full, Soft, and Fatal are percentages.}
\label{tab:hybrid_components_main}
\end{table}

\begin{table}[!t]
\centering
\footnotesize 
\setlength{\tabcolsep}{2pt} 
\renewcommand{\arraystretch}{0.88}
\begin{tabular}{clc}
\toprule
\textbf{Bits} & \textbf{Model Pair (Draft $\rightarrow$ Target)} & \textbf{Spd.} \\
\midrule
2 bpw & CodeLlama-7B $\rightarrow$ 13B-Inst. & 0.49$\times$ \\
2.5 bpw & CodeLlama-7B $\rightarrow$ 13B-Inst. & 0.54$\times$ \\
3 bpw & CodeLlama-7B $\rightarrow$ 13B-Inst. & \textbf{2.73$\times$} \\
4 bpw & CodeLlama-7B $\rightarrow$ 13B-Inst. & 2.51$\times$ \\
\midrule
3 bpw & CodeLlama-7B $\rightarrow$ 34B-Inst. & \textbf{4.09$\times$} \\
4 bpw & CodeLlama-7B $\rightarrow$ 34B-Inst. & 3.71$\times$ \\
\midrule
3 bpw & Llama-2-7B $\rightarrow$ 13B-Chat & \textbf{2.18$\times$} \\
4 bpw & Llama-2-7B $\rightarrow$ 13B-Chat & 1.81$\times$ \\
\bottomrule
\end{tabular}
\caption{End-to-end speedup on HumanEval as average draft precision varies under serial speculative decoding.}
\label{tab:ablation_bits}
\end{table}

\begin{table}[!tb]
\centering
\small
\renewcommand{\arraystretch}{0.75}
\setlength{\tabcolsep}{2.7pt} 
\begin{tabular}{lcccc}
\toprule
\textbf{Draft} & \textbf{MT-Bench} & \textbf{GSM8K} & \textbf{HumanEval} & \textbf{Avg MAT} \\
\midrule
EXL2 (MSE) & 2.93$\times$ & 2.91$\times$ & 2.90$\times$ & 5.05 \\
\textbf{OPQSpec} & \textbf{3.13$\times$} & \textbf{3.33$\times$} & \textbf{3.13$\times$} & \textbf{5.35} \\
\bottomrule
\end{tabular}
\caption{Controlled quantization comparison for 3-bit Llama-2-7B$\rightarrow$FP16-13B. Both drafts use PEARL; task columns report AR-normalized speedup.}
\label{tab:controlled_ablation}
\end{table}

\paragraph{Models and Datasets.} 
We evaluate dialogue on MT-Bench~\cite{zheng2023mtbench}, code generation on HumanEval \cite{Humaneval}, and mathematical reasoning on GSM8K \cite{gsm8k}. The main model pairs come from Llama-2 \cite{llama2}, Vicuna \cite{zheng2023mtbench}, and CodeLlama \cite{codellama}. The target-precision comparison additionally uses Llama-3-8B \cite{llama3}, with the baselines' officially released quantized weights.

\paragraph{Hardware Configuration.} Models up to 34B use RTX 3090 GPUs. On this platform, the 70B controls in Tables~\ref{tab:quantization_schedule_main} and~\ref{tab:scale_exploration} use one draft GPU and eight target GPUs. The main 70B experiments use four 80GB A800 GPUs and 32 CPU cores: one GPU runs the draft, and three hold the target. The 13B and 70B targets are partitioned by layer. Matched quantization comparisons share the GPU allocation and target precision. Appendices~\ref{app:schedule_controls} and~\ref{app:70b_controls} provide GPU maps, timing boundaries, and workloads for the additional 13B and 70B controls. Table~\ref{tab:resource_4bit} reports per-GPU throughput for 4bpw 7B$\rightarrow$FP16-13B decoding. Appendix~\ref{app:eagle3_comparison} gives the learned-draft configurations.

\paragraph{Calibration and Window Selection.} WikiText-2 supplies quantization calibration inputs and accepted-length profiles. Let $L$ count accepted draft tokens per profiling cycle. We set
\[
 \mathrm{PV}=W_{\mathrm{emp}}
 =\min\{\gamma-1,\max\{1,\lfloor\mathbb{E}[L]\rfloor\}\}.
\]
For 7B$\rightarrow$70B, $\mathbb{E}[L]=4.42$ gives pre-verification with $M=4$ (PV4). Each pair's window is fixed before evaluation and used across tasks. Appendix~\ref{app:window_partition} gives the 13B setting and accepted-length profile (Figure~\ref{fig:mat_dist}).

\subsection{Main Results}

OPQSpec achieves the highest end-to-end speedup in each model-pair/task comparison in Table~\ref{tab:main_results}. Peak speedups over AR are $6.06\times$ on HumanEval (CodeLlama 7B$\rightarrow$34B), $5.32\times$ on GSM8K, and $4.76\times$ on MT-Bench. The component comparisons below examine how draft quantization and parallel verification contribute to these gains (Tables~\ref{tab:ablation_synergy},~\ref{tab:hybrid_components_main}, and~\ref{tab:quantization_schedule_main}).

\begin{figure}[tb]
    \centering
    \includegraphics[width=\columnwidth]{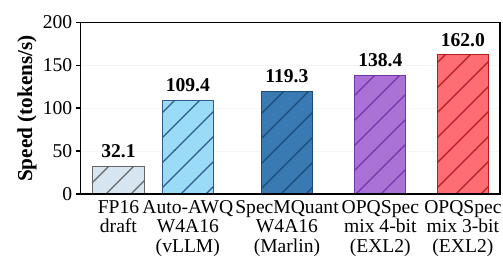}
    \caption{Draft execution efficiency and throughput for Llama-2-7B.}
    \label{fig:generation_speed}
\end{figure}

\subsection{Evaluation of Quantized Draft Model Efficiency}

\paragraph{Controlled Quantization Baselines.} Table~\ref{tab:speed} evaluates serial speculative decoding, using vLLM for SmoothQuant, AWQ, and GPTQ, and EXL2 for both EXL2 and OPQSpec drafts. SmoothQuant W8A8 reaches MAT 3.25 but gives lower end-to-end speedup than the low-bit drafts. At 4-bit, EXL2 and OPQSpec share a $4.96\times$ draft speedup; OPQSpec raises MAT from 3.01 to 3.16 and end-to-end speedup from $2.67\times$ to $2.87\times$. At 3-bit, both reach $5.47\times$ draft speedup, while end-to-end speedup increases from $2.70\times$ to $2.89\times$. These same-engine comparisons connect improved acceptance to faster decoding. Figure~\ref{fig:generation_speed} separately compares standalone draft throughput with Marlin-based execution \cite{SparseMarlin,SpecMQuant}. The higher standalone throughput at lower precision reduces drafting cost; preserving acceptance allows these savings to translate into faster speculative decoding.

\paragraph{Target-Precision Settings.} Table~\ref{tab:lossy_comparison} compares OPQSpec with QSpec~\cite{qspec} and QuantSpec~\cite{quantspec} on Llama-3-8B. QSpec quantizes target weights and QuantSpec quantizes the target KV cache; OPQSpec quantizes the draft while retaining the FP16 target. OPQSpec reaches $3.29\times$ on GSM8K and $3.00\times$ on HumanEval. QSpec is faster on MT-Bench ($2.96\times$ versus $2.54\times$).

\subsection{Ablation Studies}

\paragraph{Quantization Objective.} Table~\ref{tab:hybrid_components_main} compares MSE, single-term, two-term, and joint scores for 3-bit drafts. Joint scoring raises 13B/70B MAT from 3.51/3.21 to 3.86/3.79 and full-window acceptance from 12.88/12.63\% to 17.25/16.88\%, achieving the highest values on both targets. For 70B, cosine-only reduces the Soft rejection diagnostic from 56.12\% to 51.75\%, while KL-only reduces the Fatal diagnostic from 22.50\% to 17.38\%. Joint scoring also exceeds the two-term configurations on both targets. These allocations preserve longer accepted prefixes, reducing the suffix invalidated by a rejection. Appendix~\ref{app:sensitivity} extends the ablation to feature temperature and KL layer selection after requantization.

\paragraph{Quantization and Parallelism.} Table~\ref{tab:ablation_synergy} compares quantization (Q), parallel execution (P), and their combination. Q-only outperforms P-only across the tested model pairs, while Full achieves the highest speedups. P-only retains unquantized drafting costs, whereas Q-only remains constrained by serial verification. Combining faster drafting with overlapping verification addresses both costs.

\paragraph{Draft Precision.} Table~\ref{tab:ablation_bits} shows CodeLlama-7B$\rightarrow$13B speedup rising from $0.54\times$ at 2.5 bpw to $2.73\times$ at 3 bpw. Early rejections leave few output tokens to amortize drafting and verification costs; longer accepted prefixes can therefore yield a sharp speedup, consistent with low-bit quality transitions~\cite{Hemorrhage}. At 4 bpw, increased drafting cost reduces speedup. Appendix~\ref{app:pruning} examines the same cost--acceptance tradeoff when structural pruning precedes quantization.

\paragraph{Quantization and Pre-Verification.} The fixed-PEARL comparison in Table~\ref{tab:quantization_schedule_main} measures the effect of quantization: OPQSpec raises 70B MAT from 5.76 to 6.48 (+12.5\%) and average AR speedup from $3.10\times$ to $3.45\times$ (+11.3\%). With the OPQSpec weights fixed, PV4 further increases speedup to $3.76\times$ (+9.0\%), while MAT remains 6.47. Each change improves speed on all three tasks. The 13B control raises MAT from 5.05 to 5.35 under the same PEARL pipeline (Table~\ref{tab:controlled_ablation}), supporting quantization gains across target scales. Appendices~\ref{app:schedule_controls} and~\ref{app:70b_controls} isolate scheduling with fixed drafts and report executed suffix work, repeated timings, and MT-Bench-only 70B controls (Tables~\ref{tab:schedule_13b} and~\ref{tab:replication_70b}).

\begin{table}[!htb]
\centering
\small
\setlength{\tabcolsep}{5pt}
\begin{tabular}{lccc}
\toprule
\textbf{Task / metric} & \shortstack{\textbf{EXL2}\\\textbf{PEARL}} & \shortstack{\textbf{OPQSpec}\\\textbf{PEARL}} & \shortstack{\textbf{OPQSpec}\\\textbf{PV4}} \\
\midrule
MT-Bench & $3.39\times$ & $3.54\times$ & $\mathbf{3.89\times}$ \\
GSM8K & $4.17\times$ & $4.30\times$ & $\mathbf{4.57\times}$ \\
HumanEval & $1.74\times$ & $2.52\times$ & $\mathbf{2.81\times}$ \\
Avg. speedup & $3.10\times$ & $3.45\times$ & $\mathbf{3.76\times}$ \\
Avg. MAT & $5.76$ & $\mathbf{6.48}$ & $6.47$ \\
\bottomrule
\end{tabular}
\caption{Quantization and pre-verification for 3-bit Llama-2-7B$\rightarrow$FP16-70B. Speedups use AR as the baseline. The OPQSpec columns share draft weights; PV4 uses $W_{\mathrm{emp}}=4$.}
\label{tab:quantization_schedule_main}
\end{table}

\paragraph{Generation Fidelity.} GSM8K and HumanEval scores remain close to the AR baseline for both target models (Table~\ref{tab:task_accuracy}). The verifier follows the ordered commit and correction rule in Algorithm~\ref{alg:preverify_main}. Appendix~\ref{app:verification} reports state-transition and exact-arithmetic checks, together with the FP16 execution comparisons.

\begin{table}[!htb]
\centering
\small
\renewcommand{\arraystretch}{0.85}
\setlength{\tabcolsep}{4pt}
\begin{tabular}{lcccc}
\toprule
 & \multicolumn{2}{c}{\textbf{Target: Llama-2-13B}} & \multicolumn{2}{c}{\textbf{Target: Llama-3-8B}} \\
\cmidrule(lr){2-3} \cmidrule(lr){4-5}
\textbf{Method} & \textbf{GSM8K} & \textbf{HumanEval} & \textbf{GSM8K} & \textbf{HumanEval} \\
\midrule
AR (Target) & 0.32 & 18.90\% & 0.74 & 55.49\% \\
OPQSpec & 0.34 & 19.51\% & 0.74 & 54.88\% \\
\bottomrule
\end{tabular}
\caption{Task accuracy (5-shot for GSM8K, pass@1 for HumanEval) against the AR target baseline.}
\label{tab:task_accuracy}
\end{table}

\subsection{Post-Quantization Scale Calibration}
\label{sec:scale_explore}
We explore post-quantization distillation (PQD) after outlier-guided allocation, updating native scales to $s_g\exp(\theta_g)$ from $\theta_g=0$ with integer codes and bit-widths fixed.

For 7B calibration, $\mathcal V_t$ is the FP draft's top-32 token set and $\bar q_t$ its renormalized distribution. We minimize
\begin{equation}
\mathcal L_{\mathrm{PQD}}
=-\mathbb E_t\!\left[\sum_{v\in\mathcal V_t}
\bar q_t(v)\log\hat q_{\theta,t}(v)\right]
+\eta R(\theta).
\label{eq:pqd}
\end{equation}
Here $R$ sums mean squared log-scale updates across quantized matrices, with $\eta=10^{-4}$.

We use 128 training and 16 validation sequences of 2048 WikiText-2 tokens, with Adam ($10^{-3}$) for two epochs and $|\theta_g|\leq\log1.25$. Checkpoints maximize validation top-1 agreement, then minimize cross-entropy. Learned factors are folded into stored scales. Allocation determines where precision is spent; PQD then adjusts the scales within that fixed representation. Appendix~\ref{app:scale_calibration} specifies the native scale tensors and optimization details.

On MT-Bench, PQD raises MAT from 4.98 to 5.10 with PEARL fixed (Table~\ref{tab:scale_exploration}).

\begin{table}[!htb]
\centering\small
\setlength{\tabcolsep}{5pt}
\begin{tabular}{lccc}
\toprule
\textbf{Draft} & \textbf{EXL2} & \textbf{OPQSpec} & \textbf{OPQSpec+PQD}\\
\midrule
MAT & 4.78 & 4.98 & \textbf{5.10}\\
\bottomrule
\end{tabular}
\caption{3bpw 7B$\rightarrow$FP16-70B scale calibration with PEARL fixed (80 MT-Bench first turns, $\gamma=19$, 1024-token cap).}
\label{tab:scale_exploration}
\end{table}

\begin{figure}[!htb]
\centering
\includegraphics[width=\columnwidth]{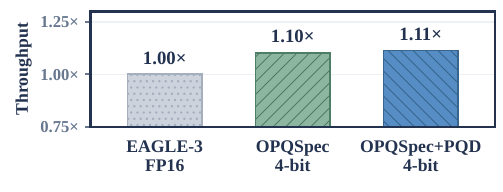}
\caption{Throughput of EAGLE-3 drafts on MT-Bench first turns with an FP16 Llama-3.1-8B target. Each 4-bit configuration is normalized to its matched FP16 control; PQD adds scale calibration.}
\label{fig:eagle_throughput}
\end{figure}

We apply activation-weighted 4-bit EXL3~\cite{exllamav3} draft-projection quantization to EAGLE-3~\cite{eagle3} and EAGLE-4~\cite{eagle4model}, then calibrate head and projection scales, respectively, on independent instructions. Evaluation uses greedy decoding at batch size one with FP16 targets. On MT-Bench first turns with Llama-3.1-8B, OPQSpec and OPQSpec+PQD improve EAGLE-3 throughput by 10.1\% and 11.4\% over matched FP16 controls, respectively (Figure~\ref{fig:eagle_throughput}). Appendix~\ref{app:eagle3_configuration} specifies the compressed components, calibration updates, and timing cohorts.

With Qwen3.8-27B, the OPQSpec+PQD serving configuration is 11.4\% faster than the official EAGLE-4 default. Appendix~\ref{app:eagle4_serving} reports the serving configuration, repeated runs, and controls with the communication setting fixed. Appendix~\ref{app:eagle4_conditional} reports conditional acceptance and draft storage for the EAGLE-4 configurations on shared prefixes.

\section{Conclusion}

OPQSpec quantizes drafts by jointly considering speculative acceptance and execution cost. Activation-weighted reconstruction, cosine similarity, and feature KL guide mixed-precision allocation against the FP draft; empirical pre-verification overlaps drafting and target verification. Same-engine, fixed-pipeline, and fixed-draft comparisons establish gains in acceptance and end-to-end throughput. Post-quantization scale calibration further improves draft acceptance within the selected representation.

\FloatBarrier

\section*{Acknowledgments}
This work was supported by the Technology Innovation Program of Hubei Province (No. 2024BAB043), the CIPS-SMP-Zhipu Large Model Fund, and the Xiaomi Open-Competition Research Program.

\bibliography{aaai2027}

\clearpage
\appendix
\setcounter{secnumdepth}{2}
\numberwithin{equation}{section}
\section{Quantization and Verification Details}
\label{app:additional_detail}

\subsection{Candidate Scoring and Reconstruction}
\label{app:alignment}
\label{app:score_normalization}
\label{app:calibration_search_space}

Algorithm~\ref{alg:opqspec_quant} expands the scoring and reconstruction pipeline in Section~\ref{sec:method}. Calibration supplies inputs and FP outputs for each attention or MLP sublayer. Each linear projection within a candidate is reconstructed using its own calibration inputs and Hessian update in Eq.~\eqref{eq:hessian_update}. The criteria in Eqs.~\eqref{eq:saliency}--\eqref{eq:hybrid_score} then compare FP and quantized sublayer outputs.

Appendix~\ref{app:sensitivity} specifies the measurement subset and candidate-wise normalization used in the sensitivity and allocation studies.

A candidate specifies a complete sublayer encoding recipe: bit mixture, group size, and scale representation. Its stored-body cost includes packed codes, scales, and metadata. Output-head precision and components retained at FP16 are specified for each study, so body bpw and whole-draft bpw identify different storage quantities.

\begin{algorithm}[!hb]
\caption{Mixed-Precision Draft Quantization}
\label{alg:opqspec_quant}
\begin{algorithmic}[1]
\STATE \textbf{Input:} FP draft $W$, calibration tokens $\mathcal D$, candidates $\mathcal B$, storage budget $B$
\FOR{each attention/MLP sublayer $k$}
  \STATE Collect calibration inputs and FP sublayer outputs $Y_k$
  \STATE Form saliency $S_k$ and projection-wise Hessians
  \FOR{each precision candidate $b\in\mathcal B$}
    \STATE Reconstruct candidate projection weights with GPTQ updates
    \STATE Evaluate $\mathcal A_{\mathrm{outlier}},\mathcal A_{\mathrm{KL}},\mathcal A_{\cos}$ from FP and candidate sublayer outputs
    \STATE Combine the scores with weights 0.6/0.1/0.3
    \STATE Record candidate error and packed storage cost
  \ENDFOR
\ENDFOR
\STATE Search assignments under $\sum_k\operatorname{cost}_k(b_k)\leq B$
\STATE Reconstruct sublayers at the selected precisions and pack their weights and metadata
\STATE \textbf{Output:} quantized draft and assignment $\{b_k\}$
\end{algorithmic}
\end{algorithm}

\subsection{Quantization Error and Speculative Acceptance}
\label{app:theory}
The connection to acceptance is clearest at the output distribution. At a fixed prefix, standard speculative sampling with target distribution $p$ and FP-draft distribution $q$ has expected one-token acceptance
\[
 a(p,q)=\sum_v\min\{p_v,q_v\}=1-\operatorname{TV}(p,q).
\]
Writing $\hat q$ for the quantized draft at the same prefix, the triangle inequality gives $\operatorname{TV}(p,\hat q)\leq\operatorname{TV}(p,q)+\operatorname{TV}(q,\hat q)$. Exchanging $q$ and $\hat q$ bounds the difference in the other direction. Substituting $a=1-\operatorname{TV}$ yields
\[
 |a(p,\hat q)-a(p,q)|\leq\operatorname{TV}(q,\hat q).
\]
Preserving the FP draft's output distribution therefore bounds the acceptance change introduced by quantization under standard speculative sampling.

The feature criteria capture complementary properties of the FP reference. Let $\delta=\hat h-h$ and $S=\operatorname{diag}(s_i)$ with $s_i>0$. Weighted reconstruction controls coordinate errors through
\[
 |\delta_i|\leq\frac{\|S^{1/2}\delta\|_2}{\sqrt{s_i}},
\]
while cosine similarity measures the directional contribution in the exact decomposition
\begin{align*}
\|\delta\|_2^2
 &=(\|h\|_2-\|\hat h\|_2)^2\\
 &\quad+2\|h\|_2\|\hat h\|_2(1-\cos(h,\hat h)).
\end{align*}
For a final hidden state and fixed output head $W$, this hidden-state error bounds the perturbation of the logit difference between tokens $a,b$:
\[
 |(w_a-w_b)^\top\delta|\leq\|w_a-w_b\|_2\|\delta\|_2.
\]
A positive FP-draft logit margin retains its ranking when it exceeds this bound.

If the output head is also quantized, write $\Delta w_v=\hat w_v-w_v$. The margin perturbation additionally contains $(\Delta w_a-\Delta w_b)^\top\hat h$, whose magnitude is bounded by $\|\Delta w_a-\Delta w_b\|_2\|\hat h\|_2$. Both hidden-state and output-head errors can therefore affect the draft's token ordering.

The channel-softmax KL term compares the normalized profiles $u=\operatorname{softmax}(h/\tau)$ and $\hat u=\operatorname{softmax}(\hat h/\tau)$:
\[
 D_{\mathrm{KL}}(u\|\hat u)
 =\log\mathbb{E}_{i\sim u}\exp(\delta_i/\tau)
  -\mathbb{E}_{i\sim u}[\delta_i/\tau].
\]
The feature KL penalizes changes in relative channel values: a uniform shift leaves its softmax profile unchanged, while weighted reconstruction still penalizes that shift. These criteria guide intermediate-layer candidate selection. Appendix~\ref{app:output_diagnostics} measures output KL and TV after scale calibration; Appendix~\ref{app:sensitivity} tests the feature criteria through requantization.

\subsection{Correctness of Parallel Verification}
\label{app:verification}
Algorithm~\ref{alg:preverify_main} separates committed output $c$ from unverified proposals $b$. Drafting records $Q_i=\hat q(\cdot\mid c\Vert b_{<i})$ at each proposal's generating prefix. Algorithm~\ref{alg:opqspec_parallel} evaluates the corresponding target distributions and tests proposals once, in prefix order. It returns only the accepted prefix and, on rejection, one corrective token.

\begin{algorithm}[tb]
\caption{Ordered Verification of a Proposal Buffer}
\label{alg:opqspec_parallel}
\textbf{Input:} committed prefix $c$, proposals $b$, stored distributions $Q$\\
\textbf{Output:} verified emissions $s$, full-acceptance flag $o$
\begin{algorithmic}[1]
\STATE Compute $p_i=p(\cdot\mid c\Vert b_{<i})$ with a causal mask
\STATE $s\gets[\,]$
\FOR{$i=1,\ldots,|b|$}
  \STATE Draw fresh $u_i\sim U(0,1)$, independently of drafting
  \IF{$u_i\leq\min\{1,p_i(b_i)/Q_i(b_i)\}$}
    \STATE $s\gets s\Vert[b_i]$
  \ELSE
    \STATE $r(v)\gets\max\{p_i(v)-Q_i(v),0\}$ for every token $v$
    \STATE Normalize $r$; draw $z\sim r$ with fresh randomness
    \STATE \textbf{return} $(s\Vert[z],\mathrm{false})$
  \ENDIF
\ENDFOR
\STATE \textbf{return} $(s,\mathrm{true})$
\end{algorithmic}
\end{algorithm}

\paragraph{Prefix and cache consistency.}
On full acceptance, the controller commits $b$ and continues with the pending proposals generated from $c\Vert b$. On rejection at position $i$, it commits $b_{<i}$ and the correction, cancels every dependent proposal, and waits for outstanding draft writes to finish. Both caches are trimmed to the accepted prefix before the correction token, then that token is processed once. Drafting restarts from the resulting committed prefix. $\mathrm{Commit}$ applies EOS and output-length limits to emitted tokens; the controller cancels pending work when decoding stops. In particular, accepting the initial pre-verification block commits its $M$ proposals; its pending $\gamma-M$ suffix still requires verification.

\paragraph{Sampling transition.}
At each prefix, verification uses the same conditional target distribution $p$ and the stored proposal distribution $Q$, including any temperature or filtering transformations. Proposal, acceptance, and residual draws use independent randomness. Discarding work after rejection leaves subsequent verification draws independent.

Let $Z=\sum_v\max\{p(v)-Q(v),0\}$. Since both distributions sum to one,
\[
 Z=1-\sum_v\min\{p(v),Q(v)\}
\]
is the total rejection probability. If $Z>0$, the normalized residual is
\[
 r(v)=\frac{\max\{p(v)-Q(v),0\}}{Z}.
\]
The accepted-proposal mass for token $v$ is $\min\{p(v),Q(v)\}$, and its corrective mass is $Zr(v)$. Their sum is
\[
 \min\{p(v),Q(v)\}+\max\{p(v)-Q(v),0\}=p(v).
\]
When $Z=0$, rejection has probability zero and residual sampling is never invoked. Thus each next committed token follows the target distribution. Induction over committed prefixes gives the target output law for the stopped sequence. After full acceptance, verification continues with the next pending block.

In greedy mode, the kernel tests equality with the target argmax and emits that argmax at the first mismatch.

\paragraph{Implementation checks.}
A 75-case state-machine test examines 4820 committed-prefix observations and 668 cache trims, and detects an injected early-commit fault. Exact rational enumeration matches autoregressive sequence probabilities in 60 sampling cases. A further 27 stage-timing cases check pipeline fill and drain.

The FP16 GPU controls also compare generated sequences with cached autoregressive decoding. Two execution-check batches record 20 and 19 measurement rows with token differences. Replay reproduces seven first-divergence signatures at the same causal prefixes under different target query shapes.

\FloatBarrier

\section{Analysis of Draft Quantization}
\label{app:ablation_hybrid}

These studies extend Table~\ref{tab:hybrid_components_main} with perplexity, output-distribution agreement, feature-temperature and layer-selection experiments, and precision-allocation controls. The tuple $\mathcal O(a,b,c)$ retains the outlier/KL/cosine order used in the main text.

\subsection{Perplexity and Speculative Acceptance}
\label{app:ppl}
Standalone perplexity and speculative acceptance favor different quantization configurations (Table~\ref{tab:ablation_ppl}). Each draft is calibrated on 128 WikiText-2 sequences of 2048 tokens. We measure its Penn Treebank PPL once and evaluate MAT separately against the 13B and 70B targets. MSE gives the lowest PPL, whereas $\mathcal{O}(6,1,3)$ gives the largest MAT for both targets. This disagreement motivates evaluating draft quantization by acceptance as well as perplexity.

\begin{table}[tb]
\centering\small
\begin{tabular}{lrrr}
\toprule
Score & PTB PPL & 13B MAT & 70B MAT\\
\midrule
MSE & 38.2 & 3.51 & 3.21\\
$\mathcal{O}(1,1,8)$ & 211.2 & 3.04 & 2.76\\
$\mathcal{O}(1,8,1)$ & 94.4 & 3.56 & 3.40\\
$\mathcal{O}(5,3,2)$ & 56.8 & 3.70 & 3.61\\
$\mathcal{O}(6,1,3)$ & 57.0 & 3.86 & 3.79\\
$\mathcal{O}(10,0,0)$ & 56.3 & 3.60 & 3.52\\
\bottomrule
\end{tabular}
\caption{Objective weights for 3-bit Llama-2-7B: Penn Treebank perplexity and MT-Bench MAT with $\gamma=10$. $\mathcal{O}$ lists outlier/KL/cosine weight ratios.}
\label{tab:ablation_ppl}
\end{table}

\subsection{Output Distribution Alignment}
\label{app:output_diagnostics}
We compare the output distributions of 3bpw EXL2 and scale-calibrated OPQSpec drafts against an FP16 Llama-2-13B-chat target. Let $p,q,\hat q$ denote the target, full-precision draft, and quantized draft distributions. KL and TV are measured over the full 32,000-token vocabulary on 960 shared prefixes, using unfiltered probabilities at $T=1$.

Greedy MAT is evaluated separately on 80 MT-Bench first turns with 50 cycles per question and $\gamma=10$.

\begin{table}[tb]
\centering\small
\begin{tabular}{lrr}
\toprule
Metric & EXL2 & OPQSpec+PQD\\
\midrule
Greedy MAT & 3.624 & 3.866\\
$D_{\mathrm{KL}}(q\|\hat q)$ & 0.4944 & 0.4177\\
$D_{\mathrm{KL}}(p\|\hat q)$ & 0.8872 & 0.8031\\
$\mathrm{TV}(q,\hat q)$ & 0.1759 & 0.1696\\
$\mathrm{TV}(p,\hat q)$ & 0.2524 & 0.2453\\
$\mathbb{E}[\mathrm{accept}]$ (\%) & 74.758 & 75.466\\
\bottomrule
\end{tabular}
\caption{Output-distribution agreement on 960 shared prefixes at $T=1$. Expected acceptance is $1-\mathrm{TV}(p,\hat q)$ under standard speculative sampling.}
\label{tab:output_diagnostics}
\end{table}

Scale-calibrated OPQSpec increases greedy MAT by 0.242 (paired-question bootstrap 95\% CI: [0.100, 0.392]) and lowers mean KL and TV relative to both the FP draft and the target (Table~\ref{tab:output_diagnostics}).

\subsection{Sensitivity to Feature Temperature and Layer Selection}
\label{app:sensitivity}
We vary the feature temperature and the layers used for KL measurement, then requantize each draft under a 3.0 stored-body-bpw cap. The candidate pool uses group size 128, a 6-bit output head, and body bit-widths $\{2,3,4,8\}$. Stored body bpw counts packed attention/MLP weights and metadata per body parameter. Evaluation uses 80 MT-Bench first turns, 50 cycles per question, $\gamma=10$, and an FP16-13B target. Feature temperature $\tau$ varies during candidate measurement; output-distribution metrics use $T=1$ throughout. Outside a selected layer range, the KL coefficient is zero and outlier/cosine coefficients are renormalized to $2/3$ and $1/3$.

Candidate measurement uses eight WikiText-2 sequences of 1024 tokens; reconstruction uses 128 sequences of 2048 tokens. Within each measurement sequence, reconstruction error is averaged over output coordinates, cosine similarity over token vectors, and channel-softmax KL over tokens. Component scores are then averaged over sequences before their weighted combination.

The Base column uses the component scores defined in Section~\ref{sec:method}. For the Normalized column, we rescale each component across the candidates of a sublayer. For component $i$ in sublayer $k$, let $a^{\min}_{i,k}$ and $a^{\max}_{i,k}$ be its minimum and maximum scores across the candidate pool. We use
\[
 \mathcal A^{\mathrm{norm}}_{i,k}(b)
 =\frac{\mathcal A_{i,k}(b)-a^{\min}_{i,k}}
 {a^{\max}_{i,k}-a^{\min}_{i,k}}.
\]
A constant component receives score one. The normalized components are combined with outlier/KL/cosine weights 0.6/0.1/0.3. The normalization rule is selected using FP-draft output TV on 1024 held-out WikiText-2 prefixes and fixed before MT-Bench evaluation. These prefixes come from 16 held-out sequences, with 64 positions per sequence; the FP draft supplies the reference probabilities.

Each setting uses one native allocation search followed by full reconstruction. Python, NumPy, and PyTorch use seed 1234; the native annealer uses random-device initialization. Temperatures and layer masks are fixed before MT-Bench evaluation.

\begin{table}[tb]
\centering\small
\begin{tabular}{lrr}
\toprule
Setting & Base MAT & Normalized MAT\\
\midrule
$\tau=5$, all layers & 3.233 & 4.022\\
$\tau=10$, all layers & 3.215 & 3.964\\
$\tau=20$, all layers & 3.106 & 4.057\\
$\tau=10$, layers 0--10 & 3.016 & 3.966\\
$\tau=10$, layers 11--21 & 3.258 & 4.121\\
$\tau=10$, layers 22--31 & 3.097 & 4.134\\
\bottomrule
\end{tabular}
\caption{Sensitivity to feature temperature and KL layer selection after requantization at a 3.0 stored-body-bpw cap. Layer ranges restrict the KL term; the other criteria remain active throughout. Normalized denotes candidate-wise score normalization.}
\label{tab:feature_sensitivity}
\end{table}

Across shared temperatures $\tau=5,10,20$, MAT ranges from 3.106 to 3.233 with the base score and from 3.964 to 4.057 with candidate normalization (Table~\ref{tab:feature_sensitivity}). The preferred layer range also changes: middle-layer KL reaches 3.258 with the base score, while late-layer KL reaches 4.134 with candidate normalization.

\subsection{Precision Allocation}
\label{app:allocation_profile}
\begin{figure}[htbp]
    \centering
    \includegraphics[width=0.95\linewidth]{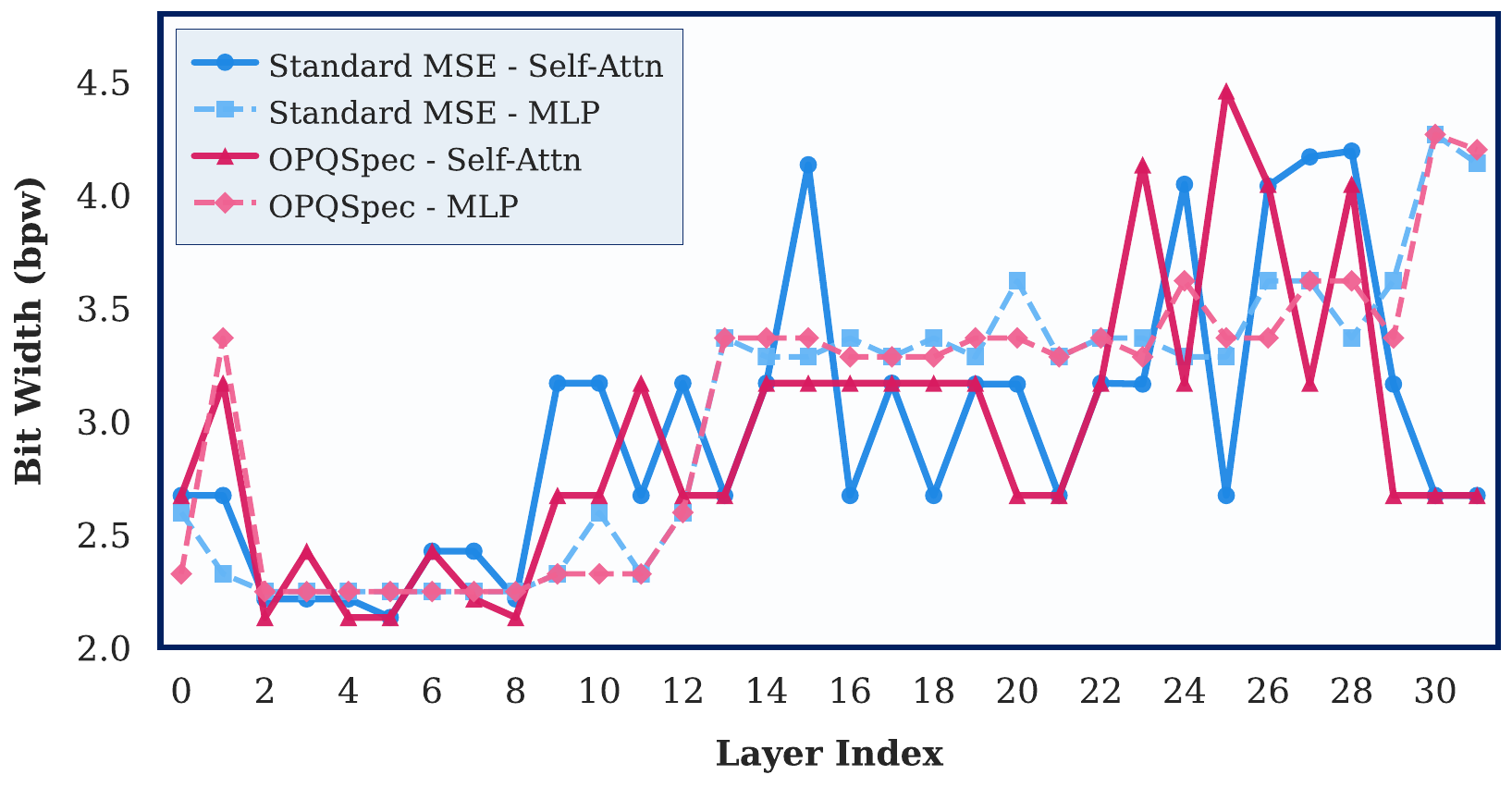}
    \caption{Layer-wise bit-width allocation under a 3-bit budget (OPQSpec vs. MSE).}
    \label{fig:bitwidth_allocation}
\end{figure}

Figure~\ref{fig:bitwidth_allocation} compares OPQSpec and MSE allocations under a 3-bit budget. The assignments differ most in attention modules, including early layers such as Layer 1. This variation is consistent with prior observations of uneven outlier sensitivity across layers \cite{outlier}.

We compare depth-uniform, greedy, and joint allocation with the WikiText-2-selected candidate normalization (Appendix~\ref{app:sensitivity}). Candidates use group size 128, $\tau=10$, and a 6-bit output head. Depth-uniform repeats one encoding across depth within attention and MLP groups. With $p=1.5$, greedy prioritizes objective reduction per additional stored bit, and joint allocation uses simulated annealing.

\begin{table}[!htbp]
\centering\small
\begin{tabular}{lrr}
\toprule
Allocation & Stored body bpw & MAT\\
\midrule
Depth-uniform & 2.929 & 3.385\\
Greedy & 2.999 & 3.957\\
Joint & 3.000 & 3.964\\
\bottomrule
\end{tabular}
\caption{Allocation on 80 MT-Bench first turns under a 3.0 stored-body-bpw cap (7B$\rightarrow$FP16-13B, $\gamma=10$).}
\label{tab:allocation_controls}
\end{table}

Joint allocation improves MAT by 17.1\% over depth-uniform (Table~\ref{tab:allocation_controls}).

\subsection{Native Scale Calibration}
\label{app:scale_calibration}
The 7B drafts in Tables~\ref{tab:output_diagnostics} and~\ref{tab:replication_70b} use the scale update, loss, and WikiText-2 split specified with Eq.~\eqref{eq:pqd}. The implementation optimizes log-multipliers of the native \texttt{q\_scale\_max} group maxima. Packed weight codes, per-channel scale codes, group assignments, and normalization weights remain fixed.

The FP draft's top-32 probabilities are cached once and reused during optimization. We use seed 1234, clip the gradient norm to 1.0, and evaluate validation agreement and cross-entropy every 32 updates. Each parameter update is clamped to the log-scale bound given in the main text. Export folds the selected multipliers into the native group maxima before packed-weight inference.

Candidate-score normalization acts before allocation; PQD acts afterward on weight scales within the selected representation. The learned-draft variants in Appendix~\ref{app:eagle3_comparison} adapt the calibration loss and trainable scale tensors to each architecture, with their own instruction splits and checkpoint selection.

\FloatBarrier

\section{Parallel Verification Experiments}
\label{app:window_partition}

Pre-verification partitions a draft block so that the target can begin verification before drafting finishes. We choose its window from WikiText-2 acceptance lengths before benchmark evaluation. Let $L$ count accepted draft proposals in a cycle and $\gamma$ denote the proposal limit. We set
\[
 W_{\mathrm{emp}}=\mathrm{PV}
 =\min\{\gamma-1,\max\{1,\lfloor\mathbb{E}[L]\rfloor\}\}.
\]
The mean accepted length is $\mathbb{E}[L]=4.42$ for 7B$\rightarrow$70B and 3.20 for 7B$\rightarrow$13B, giving PV4 and PV3, respectively. Each model pair uses one window across evaluation tasks.

\begin{figure}[!hb]
\centering
\includegraphics[width=\linewidth]{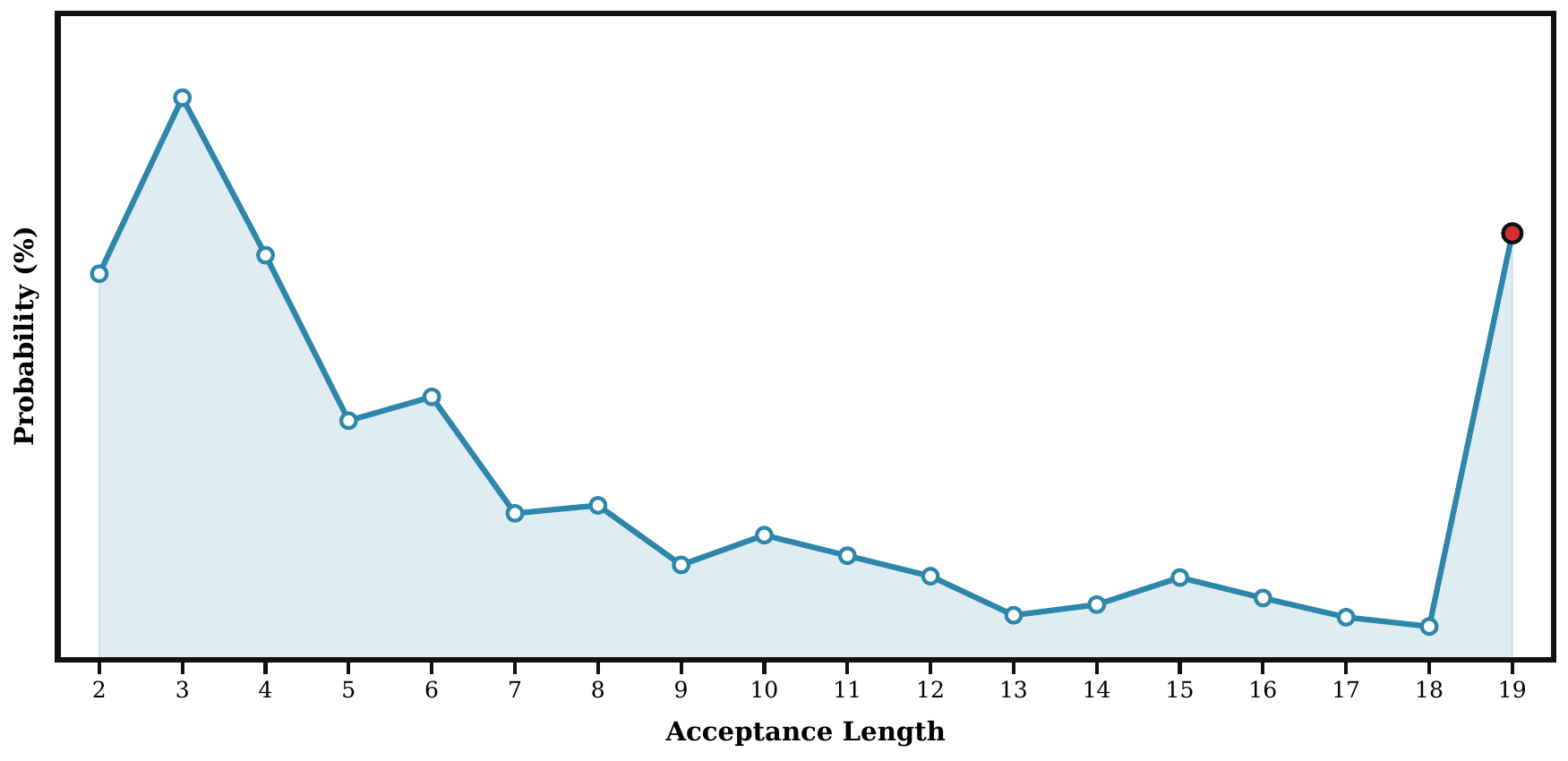}
\caption{Accepted-draft-length profile for Llama-2-7B$\rightarrow$70B. The full-window peak is at $L=19$; the WikiText-2 mean determines PV4.}
\label{fig:mat_dist}
\end{figure}

\subsection{Latency Analysis}
\label{app:latency}
For two independent stages without cancellation, let $a_j$ and $b_j$ denote the drafting and verification durations of segment $j$. Their completion times satisfy
\[
 D_j=D_{j-1}+a_j,\qquad V_j=\max\{D_j,V_{j-1}\}+b_j,
\]
with $D_0=V_0=0$. When the stage durations are constant at $d$ and $v$, respectively, the completion time for $m$ segments is
\[
 V_m=d+v+(m-1)\max\{d,v\}.
\]
The first segment incurs both drafting and verification latency; subsequent segments advance at the slower stage's rate. The expression therefore includes pipeline fill and drain.

OPQSpec begins with $M=W_{\mathrm{emp}}$ draft tokens and overlaps their verification with generation of the $\gamma-M$ suffix. If the prefix is accepted, suffix verification overlaps with generation of the next draft block. Let $C_{\mathrm{micro}}$ and $C_{\mathrm{decision}}$ account for communication and cache updates at the corresponding stage boundaries. The stage critical paths are
\begin{align*}
T_{\mathrm{pre}}&=D_{\mathrm{initial}}(M)+C_{\mathrm{micro}}\\
&\quad+\max\{D_{\mathrm{tail}}(\gamma-M),V(M)\}+C_{\mathrm{decision}},\\
T_{\mathrm{post}}(n)&=\max\{D_{\mathrm{next}}(\gamma),V(n)\}+C_{\mathrm{decision}}.
\end{align*}
The first post-verification stage verifies $n=\gamma-M$ tokens, while later accepted blocks use $n=\gamma$. A rejection cancels proposals that depend on the rejected prefix, realigns the caches, and returns execution to pre-verification. The wall-clock measurements below include the suffix computation performed before cancellation and the cost of restarting the pipeline.

\subsection{Scheduling Efficiency}
\label{app:schedule_controls}
With identical 3bpw Llama-2-7B draft weights and an FP16 Llama-2-13B-chat target, PV3 increases throughput by 23.4\% over PEARL and reduces target calls by 17.7\%, while MAT remains similar (Table~\ref{tab:schedule_13b}). Earlier verification also reduces discarded suffix work. An untimed trace of eight category representatives, totaling 1024 emitted tokens, records 1719 computed suffix positions discarded after rejection under PEARL and 970 under PV3, a reduction of 43.6\%.

\begin{table}[!hbt]
\centering\small
\begin{tabular}{lrrr}
\toprule
Schedule & MAT & Tokens/s & Target calls\\
\midrule
PEARL & 4.405 & 28.012 & 3968\\
PV3 & 4.431 & 34.560 & 3265\\
\bottomrule
\end{tabular}
\caption{Fixed-draft scheduling on MT-Bench with a 3bpw draft and FP16-13B target. Results aggregate three restarts (12,288 emitted tokens per schedule). The 95\% CI for the throughput gain is 18.7--28.1\%.}
\label{tab:schedule_13b}
\end{table}

With a 4bpw draft and PV3, OPQSpec increases throughput by 59.8\% over AR and by 6.5\% per active GPU (Table~\ref{tab:resource_4bit}). AR uses the two target GPUs; speculative decoding adds one draft GPU. The per-GPU ratio is therefore $(\mathrm{TPS}_{\mathrm{SD}}/3)/(\mathrm{TPS}_{\mathrm{AR}}/2)$.

\begin{table}[!htbp]
\centering\small
\setlength{\tabcolsep}{4pt}
\begin{tabular}{lrrr}
\toprule
Decoder & \shortstack{Active\\GPUs} & \shortstack{Throughput\\ratio} & \shortstack{Per-GPU\\ratio}\\
\midrule
FP16 AR & 2 & 1.000 & 1.000\\
OPQSpec 4bpw / PV3 & 3 & 1.598 & 1.065\\
\bottomrule
\end{tabular}
\caption{Resource efficiency with a 4bpw Llama-2-7B draft body and FP16-13B target. Ratios use this experiment's AR timings. The 95\% CI for the per-GPU throughput gain is 5.5--7.5\%.}
\label{tab:resource_4bit}
\end{table}

Both 13B comparisons use the first two questions from each MT-Bench category: 16 first-turn prompts of 23--236 input tokens. We use greedy decoding, batch size one, $\gamma=19$, and 256 output tokens per question. One RTX 3090 holds the draft and two hold the target, with 20 decoder layers each. The software stack is PyTorch 2.4.0+cu121 and Transformers 4.41.0, with PCIe PIX connectivity.

Each comparison uses three independent process restarts. The PEARL/PV3 comparison reloads the models and rotates method order. In the 4bpw comparison, the target remains resident within each restart and AR is timed last. Throughput divides emitted tokens by elapsed time, including prefill, decoding, communication, synchronization, and rollback; loading, tokenization, warmup, and tracing are untimed. MAT counts accepted proposals per completed logical cycle. The intervals in Tables~\ref{tab:schedule_13b} and~\ref{tab:resource_4bit} use restart-level log throughput ratios and a $t$ interval with two degrees of freedom.

\subsection{Evaluation with a 70B Target}
\label{app:70b_controls}
With OPQSpec weights fixed, PV4 increases throughput by 17.7\% over PEARL on the 70B target. Combining scale calibration and PV4 gives a 21.9\% gain over EXL2/PEARL. Under PEARL, replacing EXL2 with OPQSpec increases MAT, with a further gain from scale calibration (Table~\ref{tab:replication_70b}).

The FP16 Llama-2-70B-chat target occupies eight RTX 3090 GPUs with ten decoder layers each; the 7B draft occupies a ninth. All configurations use 80 MT-Bench first turns in one timing pass, with greedy decoding, $\gamma=19$, and 1024 output tokens per question. PQD follows Appendix~\ref{app:scale_calibration}.

\begin{table}[!hbt]
\centering\small
\begin{tabular}{lrrr}
\toprule
Draft / schedule & MAT & Tokens/s & Ratio\\
\midrule
EXL2 / PEARL & 4.784 & 16.083 & 1.000\\
OPQSpec / PEARL & 4.975 & 16.320 & 1.015\\
OPQSpec / PV4 & 4.977 & 19.204 & 1.194\\
OPQSpec+PQD / PEARL & 5.105 & 16.613 & 1.033\\
OPQSpec+PQD / PV4 & 5.154 & 19.600 & 1.219\\
\bottomrule
\end{tabular}
\caption{Quantization and pre-verification with a 70B target on MT-Bench. Ratios are relative to EXL2/PEARL. For fixed OPQSpec weights, the 95\% question-bootstrap CI for the PV4 throughput gain is 16.1--19.2\%.}
\label{tab:replication_70b}
\end{table}

Table~\ref{tab:quantization_schedule_main} reports three-task means relative to AR.

\subsection{Entropy and Token Rejection}
\label{app:entropy}
Rejections concentrate at high-entropy decisions: in scheduling traces, rejection rates rise from 1.14\% in the pooled lowest target-entropy quartile to 49.91\% in the highest. Overall, 361 of 2113 visited proposals are rejected. Entropy is computed from unfiltered $T=1$ target probabilities.

Output disagreement shows a similar pattern in the shared-prefix analysis of Appendix~\ref{app:output_diagnostics}. Across its 960 prefixes, EXL2's output TV and target entropy have Spearman correlation 0.8466. Controlling for question and prefix position gives a TV slope of 0.2785 per nat (question-bootstrap 95\% CI: 0.2003--0.4094).

\FloatBarrier

\section{Quantization of Learned Draft Models}
\label{app:eagle3_comparison}

We apply activation-weighted native EXL3 quantization~\cite{exllamav3} to EAGLE-3~\cite{eagle3} and EAGLE-4~\cite{eagle4model} draft projections. Calibration uses FP-draft outputs on independent instruction splits. Throughput evaluations use the frameworks' native tree verifiers and FP16 targets.

\subsection{EAGLE-3 Configuration}
\label{app:eagle3_configuration}
The draft and Llama-3.1-8B target share one RTX 3090. We use a 60-node tree with depth 7, top-$k=10$, and a 512-token cap. The seven body projections and output head occupy 4.00557 stored bpw. PQD fits head scales with full-distribution FP-draft KL for four epochs, using learning rate $10^{-4}$, regularization $10^{-3}$, and 16 validation instructions for checkpoint selection.

Each pass covers 80 MT-Bench first turns with batch size one and greedy decoding. Figure~\ref{fig:eagle_throughput} uses two passes for OPQSpec and one for OPQSpec+PQD, each normalized to the FP16 control from its corresponding runs.

\subsection{EAGLE-4 Serving Configuration}
\label{app:eagle4_serving}
EAGLE-4 uses its official adaptive tree and a Qwen3.8-27B target tensor-parallelized over four RTX 3090 GPUs. Each configuration covers 80 MT-Bench first turns across three independent server starts in rotated order, with concurrency one, eight warmup requests, and a 128-token cap. The official default uses automatic NCCL selection; OPQSpec uses Ring communication.

Each tensor-parallel rank stores 217,923,648 bytes of compressed projections; fusion and candidate-head components retain FP16. Calibration fits local projection outputs for eight epochs at learning rate $5\times10^{-4}$, then conditional outputs for eight epochs at $2\times10^{-4}$ with hidden-MSE weight 0.25. Checkpoints are selected using native packed weights on held-out instructions.

OPQSpec+PQD increases throughput by 11.4\% over the official default and by 1.7\% over the original draft with Ring enabled.

\subsection{Conditional Acceptance of EAGLE-4 Drafts}
\label{app:eagle4_conditional}
The fixed-chain experiment uses a separate conditional-acceptance checkpoint on 626 shared prefixes from 80 questions. Drafts propose seven-token greedy chains against the FP16 target; conditional MAT is their mean accepted-prefix length.

The draft retains its 128-candidate output head. The seven compressed projections occupy 4.00444 stored bpw. Active storage includes shared FP16 embedding and head tensors.

\begin{table}[!htbp]
\centering\small
\setlength{\tabcolsep}{3.8pt}
\begin{tabular}{lrrr}
\toprule
Draft & Cond. MAT & GiB & Whole bpw\\
\midrule
\multicolumn{4}{l}{\textit{EAGLE-4}}\\
Original FP16 & 3.107 & 5.754 & 16.000\\
EXL3 4-bit body & 3.099 & 5.146 & 14.310\\
OPQSpec 4-bit body & 3.123 & 5.146 & 14.310\\
OPQSpec 4-bit body+PQD & 3.134 & 5.146 & 14.310\\
\bottomrule
\end{tabular}
\caption{EAGLE-4 conditional acceptance and active storage on shared prefixes. The seven-token-chain protocol uses an FP16 Qwen3.8-27B target. GiB and whole-draft bpw include the FP16 components.}
\label{tab:eagle4_conditional}
\end{table}

Calibration fits FP-draft candidate-support KL and relative hidden MSE (weight 0.1) for four epochs, using 32 training and 16 validation instructions, 32 rows per prompt, learning rate $10^{-3}$, and scale regularization $10^{-3}$.

At equal active storage, conditional MAT rises from EXL3's 3.099 to 3.123 with OPQSpec and 3.134 with PQD (Table~\ref{tab:eagle4_conditional}).

\FloatBarrier

\begin{samepage}
\section{Structural Pruning}
\label{app:pruning}
Removing approximately 10\% of Llama-2-7B-chat blocks with SLEB~\cite{SLEB} accelerates AWQ-4bit drafting by $1.12\times$ (Table~\ref{tab:pruning_tradeoff}). The acceptance loss offsets this draft-speed gain, reducing end-to-end throughput by 12.9\%.

\end{samepage}

\begin{table}[!hb]
\centering\small
\begin{tabular}{lrrr}
\toprule
Draft & Draft speed & MAT & E2E ratio\\
\midrule
AWQ-4bit & 1.00 & 5.18 & 1.000\\
SLEB+AWQ-4bit & 1.12 & 4.03 & 0.871\\
\bottomrule
\end{tabular}
\caption{Structural pruning with 4-bit AWQ ($\gamma=6$). Speed ratios use the unpruned AWQ draft.}
\label{tab:pruning_tradeoff}
\end{table}

\FloatBarrier
\end{document}